\documentclass[11pt]{article}

\usepackage[preprint]{acl}

\usepackage{times}
\usepackage{latexsym}
\usepackage{xurl}
\usepackage{hyperref}
\usepackage{algorithm}
\usepackage{algpseudocode}
\usepackage[T1]{fontenc}

\usepackage[utf8]{inputenc}
\usepackage{amsfonts}
\usepackage{amsmath}

\newcommand{\fig}{\textsc{FIG}}

\usepackage{microtype}
\usepackage{booktabs}
\usepackage{float}

\usepackage{inconsolata}

\usepackage{graphicx}

\title{Democratizing AI Safety Training: A Framework for Federated Inference Guardrail Deployed on Language Models}

\author{Akshit Srivastava \\
  Independent Researcher \\
  \texttt{akshit0405@gmail.com} \\\And
  Pin-Yu Chen \\
  IBM Research \\
  \texttt{pin-yu.chen@ibm.com} \\}

\begin{document}
\maketitle
\begin{abstract}
Large Language Models (LLMs) are widely used for distributed inference, where separate instances of the models, each serving their own users, such as LLM-powered devices across a hospital’s wards or agents from a multi-agent system. Ideally, each of these instances needs safety guardrails trained centrally on labelled data. However, these data are often inaccessible across deployments due to privacy and data-sharing constraints and dedicated guard models are often too large to run alongside small, locally deployed models. Hence, this paper presents Federated Inference Guardrail (FIG), a framework in which LLM deployments contribute their activation statistics across harmful and benign data classes captured during inference to build a shared guardrail in a closed form and in a single round, without prompt sharing and with no iterative optimizations. Across two model families and three safety tasks, FIG matches a centrally trained probe on all data, improving AUPRC by up to 2.6$\times$ over a guardrail built by a single deployment alone, and outperforms dedicated guard models while adding over 40$\times$ less latency. Within FIG, adding noise once to the shared statistics comes within 0.015 AUPRC of differentially private training (DP-SGD) at strong privacy, in one round instead of about 1,200 training rounds.
\end{abstract}

\section{Introduction}

Large Language Models (LLMs) have been increasingly popular, subjecting them to increased reasoning capabilities and deployments across devices that range from high-compute servers to edge devices ~\citep{wang2025empowering}. However, these deployments require resistance to misalignment and adversarial prompts that can potentially lead to anomalies like leakage of sensitive information and harmful instructions~\citep{abdelfattah2026knnguard,pathade2025red}.

To address these risks, prior studies introduced several guardrails for helping system avoid such anomalies in a deployed environment. These guardrails are often dedicated guard models like Llama Guard ~\citep{inan2023llama}, Granite Guardian ~\citep{padhi2024granite} or lightweight probes trained on a model’s internal activations ~\citep{zou2023representation}, and each of them requires central training with the help of labelled prompts and/or responses. 

\begin{figure*}[t]
\centering
\includegraphics[width=\textwidth]{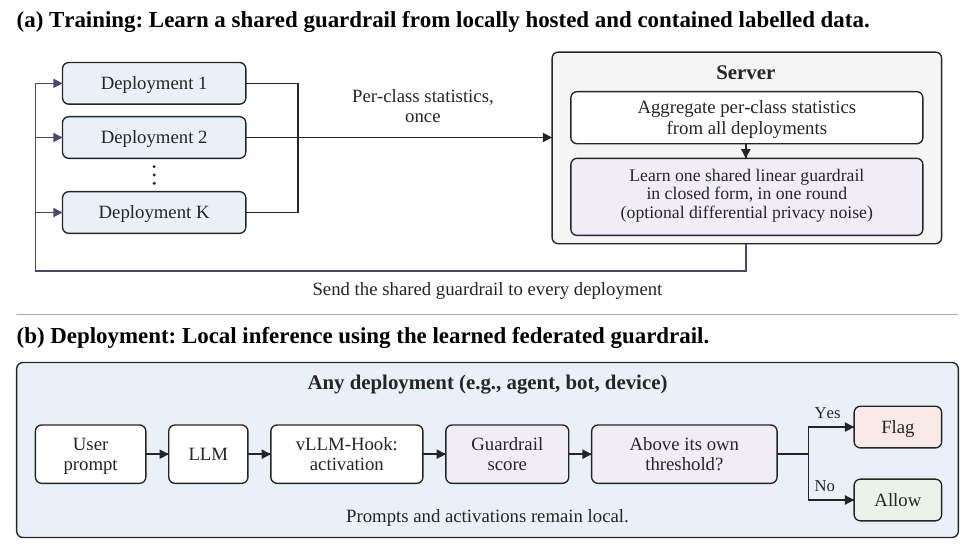}
\caption{\fig{} in two stages. (a) Training: each deployment uploads per-class statistics of its labelled data once; the server combines them into one shared linear guardrail, optionally adding differential-privacy noise, and sends it back to every deployment. (b) Deployment: each deployment scores its own incoming prompts with the shared guardrail, using activations from vLLM-Hook, and flags a prompt whose score exceeds its own threshold.}
\label{fig:overview}
\end{figure*}

However, in distributed inference scenarios, it is challenging for the institutions that need guardrails the most to fulfil these requirements, as the adversarial prompts may target several deployments at once. Here a deployment is a separate instance of a model that serves its own users and keeps the data it receives. These deployments can be a bank’s support bot, hospital’s assistant or on-device models, and sometimes these prompts themselves contain the sensitive information about the user which must be secured within the deployment. There were only a few examples in our experiments that could build a good guardrail, where in ToxicChat fleet ~\citep{lin2023toxicchat}, only 12 out of 50 deployments had enough examples for building one. The dedicated guard models are LLMs themselves, which are computationally expensive to run alongside a small model on modest hardware, indicating a need for joint learning without pooling the data. Federated Learning provides a solution by training a shared model, where many clients hold individual (local) private training data ~\citep{mcmahan2017communication}. However, it needs to be trained over many communication rounds, exposes per-round updates and must be rerun with each instance of a participant joining or leaving. 

The paper proposes to use internal representations that each self-hosted deployment computes for each prompt during ordinary inference, which existing frameworks like vLLM-Hook ~\citep {ko2026vllm} expose in a single forward pass. A linear guardrail which is trained by Linear Discriminant Analysis (LDA) depends on statistics including class-wise counts, sums and second-order moments ~\citep{hastie2009elements} and each of these is the aggregated sum of the corresponding statistics from individual deployments. 

Concretely, we:
\begin{enumerate}
    \item Introduce Federated Inference Guardrail (FIG), which is a one-shot, closed-form framework that allows LLM deployments to build shared guardrails from the aggregated sum of statistics from the activations captured during inference time without explicit prompt-sharing, and allows the participants to join or leave the deployment precisely.
    \item Evaluate FIG across two model families and three different safety tasks to compare it with a centrally trained probe (0.853 vs.\ 0.854 AUPRC, ToxicChat), and further outperform dedicated guard models while introducing over 40$\times$ less latency per prompt, including mixed-precision fleets and extremely skewed labels.
    \item Analyze existing differential privacy mechanisms within FIG by introducing noise to the aggregated statistics with gradient-based private training methods such as DP-SGD ~\citep{abadi2016deep} and DP-FedAvg ~\cite{brendan2018learning}, and compare when each is preferable, given the privacy budget, communication, and churn.
    \item Measure the leakage by shared statistics on threats like membership inference risks, and open-source implementations built on vLLM and vLLM-Hook.
\end{enumerate}

\section{Related Works}
\paragraph{Guard Models and Activation Probes:} The dedicated guard models for prompt classification and responses against hazard taxonomy ~\citep{inan2023llama, padhi2024granite} are quite accurate, but these models are LLMs which are computationally expensive to run alongside a serving model. An alternative method to which is to read the model’s own hidden states, where KNNGuard ~\citep{abdelfattah2026knnguard}  introduces a training-free guardrail from hidden activations with a small labelled bank and nearest-neighbour voting. Similarly,  NeuroFilter ~\citep{das2026neurofilter} addresses privacy violations by building activation-based detectors. However, both of them assume the labelled data exist in a single place, but neither of them supports federated learning or differential privacy. FIG implements the same activation-probe idea but builds the probe from the statistics contributed over different individual deployments. 

\paragraph{One-shot and closed-form federated learning: } Previous methods like Federated Averaging ~\citep{mcmahan2017communication} and its private variants are based on iterative training over multiple rounds, and closed-form alternatives are able to fit a model in one round from aggregated statistics, wherein analytic federated learning ~\citep{he2025afl} is used for image classification with pre-trained models without privacy, and one-shot federated ridge regression ~\citep{alsulaimawi2026one} on synthetic data, where the noise is introduced once per client, which the author reports to under-perform iterative-training under a tight privacy-budget $\epsilon$. FIG implements the same principle in a setting where LLM deployments builds federated inference-time guardrails over their own activations.   

\paragraph{Differential privacy for linear models:} There are different mechanisms to train a differentially private model, which includes gradient perturbation or output perturbation of appropriately data-dependent statistics. One such method is DP-SGD ~\citep{abadi2016deep} with a Rényi differential privacy (RDP) ~\citep{yousefpour2021opacus} accountant that trains a private classifier through cumulative privacy loss under iterative sub-sampled training, with secure aggregation, which corresponds to example-level DP federated learning. Furthermore, DP-FedAvg ~\citep{brendan2018learning} focuses on protecting entire participants rather than single examples to address user-level privacy. In an alternative method, releasing noisy sufficient statistics offers a non-iterative approach, which we calibrate with an analytic Gaussian mechanism ~\citep{balle2018improving} and compare it to both gradient methods.

\section{FIG: Federated Inference Guardrail}
\label{sec:method}
\subsection{Problem Formulation} 	 	 	
Let a set  $\mathcal{D} = \{D_1, \dots, D_K\}$  represent K deployments, each serving a model $M$, possibly at different quantization levels. Assume that a deployment $D_k$ runs $M_k$, a variant of model $M$ at different numerical precisions (e.g., FP16, 4-Bit), resulting in slight changes in activations. There are $n_k$ labelled prompts $\{(x_{k,i}, y_{k,i})\}_{i=1}^{n_k}$, with $y_{k,i} \in \{0, 1\}$ (0: benign, 1: harmful) held by each deployment $D_k$, which runs $M_k$ on vLLM-Hook to capture activations $h_{k, i} \in \mathbb{R}^d$: the residual stream vector of $M_k$ at the last prompt token after a fixed layer $l$. 

In this paper, we aim to build one shared linear guardrail $g(h) = w^{\top} h$ without any prompt or activation leaving its deployment, and each of these deployments flags any prompt with a score that exceeds its own threshold $\tau_k$. 

We also assume a server to follow the protocols and try to infer prompts from what it receives, and differentiate three properties: (1) \emph{data locality}, where prompts and individual activations stay on the deployment, (2) \emph{federated aggregation}, where only per-class summed statistics are passed (\S\ref{sec:stats}) and (3) \emph{differential privacy} (\S\ref{sec:dp}). Data locality and aggregation alone do not guarantee privacy for individual prompts, as the summed statistics may leak, especially when a deployment holds only a few of them (\S\ref{sec:leak}). Differential privacy helps to bound this leakage.

\subsection{Statistics and Guardrail}
\begin{algorithm}[t]
\caption{\fig{}}
\label{alg:fig}
\begin{algorithmic}[1]
\For{each deployment $D_k$} \Comment{locally}
  \For{$c \in \{0, 1\}$}
    \State $n_c^{(k)} \gets |\{i : y_{k,i} = c\}|$
    \State $s_c^{(k)} \gets \sum_{i: y_{k,i}=c} h_{k,i}$
    \State $Q_c^{(k)} \gets \sum_{i: y_{k,i}=c} h_{k,i} h_{k,i}^{\top}$
  \EndFor
  \State send $(n_c^{(k)}, s_c^{(k)}, Q_c^{(k)})_{c}$ to the server, once
\EndFor
\State $n_c, s_c, Q_c \gets$ sums over $k$ \Comment{server}
\State $\mu_c \gets s_c / n_c$
\State $\Sigma \gets \frac{1}{n_0 + n_1 - 2} \sum_c (Q_c - n_c \mu_c \mu_c^{\top})$
\State $\hat\Sigma \gets (1 - \lambda)\Sigma + \lambda \frac{\mathrm{tr}(\Sigma)}{d} I$
\State $w \gets \hat\Sigma^{-1} (\mu_1 - \mu_0)$
\State send $w$ to every deployment
\State \textbf{Join/leave:} add/subtract the statistics of $D_k$, repeat lines 9--14
\State \textbf{Inference at $D_k$:} flag $x$ if $w^{\top} h(x) > \tau_k$
\end{algorithmic}
\end{algorithm}
\label{sec:stats}

As summarized in Algorithm~\ref{alg:fig}, for each class  $c \in \{0,1\}$, each deployment $D_k$ shares the count, sum, and second moments of its activations: 
\begin{equation}
    \begin{gathered}[b]
        n_c^{(k)} = |\{i : y_{k,i} = c\}|, \quad s_c^{(k)} = \sum_{i: y_{k,i} = c} h_{k,i}, \\
        Q_c^{(k)} = \sum_{i: y_{k,i} = c} h_{k,i} h_{k,i}^{\top}.
    \end{gathered}
\end{equation}
The server computes and reports an aggregate of these statistics over deployments, $n_c = \sum_k n_c^{(k)}$ (likewise $s_c$, $Q_c$), and forms class means $\mu_c = s_c / n_c$ and the pooled within-class covariance. 
\begin{equation}
\Sigma = \frac{1}{n_0 + n_1 - 2} \sum_{c} \left( Q_c - n_c \mu_c \mu_c^{\top} \right).
\end{equation}

With shrinkage towards the scaled identity, $\hat\Sigma = (1 - \lambda)\Sigma + \lambda \tfrac{\mathrm{tr}(\Sigma)}{d} I$ (fixed $\lambda = 0.1$), the guardrail is the linear discriminant.

\begin{equation}
w = \hat\Sigma^{-1} (\mu_1 - \mu_0).
\end{equation}

Difference-of-Means (DoM) is a cheaper variant ~\citep{marks2023geometry,arditi2024refusal}, computing $w = \mu_1 - \mu_0$ and needs only $n_c$ and $s_c$.

The result is exactly the LDA fitted on the pooled data, as every statistic is a sum and does not depend on the prompt split across the deployments, including the ones that only hold a single class. A layer can be identified using the same statistics, where for each candidate layer, the server computes a Mahalanobis separation $(\mu_1 - \mu_0)^{\top} \hat\Sigma^{-1} (\mu_1 - \mu_0)$ to pick the largest; this method demands no extra round or held-out data for execution.  

Irrespective of the selected layer, the inference rule reuses the activation computed by the LLM while responding to the prompt, and hence FIG requires no second model or extra forward pass. vLLM-Hook reads this hidden state $h$ during the same forward pass without modifying the computation, and the LLM still produces its own response. The guardrail computes a single dot product $w^{\top} h$, and flags the prompt if the computed score exceeds the deployment's threshold $\tau_k$, which costs considerably less when compared to dedicated guard models (\S\ref{sec:guards}).

\subsection{Join or Leave}
Any deployment joining the environment adds its corresponding statistics to the aggregated sum and subtracts while it leaves, and thus both result in the guardrail that would be constructed from scratch on a new or different set of deployments, so unlearning is precise and costs only one solve. In the case of no differential privacy, the difference between the guardrail before and after the removal reveals the statistics of the removed deployment.

\subsection{Differential Privacy within FIG}
\label{sec:dp}

FIG is a generic framework that allows any privacy mechanism that applies to the sum of statistics, or to training a linear model to be used within it. This paper does not propose a new DP mechanism, but we study existing families within FIG to determine when each is preferable. 
We study Differential Privacy (DP) as an orthogonal mechanism to FIG across two families of mechanisms:

\textbf{Aggregation-based:} We perform an example-level DP where two collections of prompts are considered adjacent if one is obtained from the other with the addition or removal of a single prompt. The activations are normalized for each prompt contributing to class-level statistics $(n_c, s_c, Q_c)$  so that a single prompt transforms these statistics by at most $\sqrt{3}$ in $L_2$ norm (1 in the count, 1 in the sum, 1 in the Frobenius norm of the second moment). The deployments add the Gaussian Noise in shares inside secure aggregation, so the server only sees the noisy aggregated statistics ~\citep{balle2018improving}. 

We report per-class counts and sums and a single second moment  $Q_0 + Q_1$ aggregated over classes to preserve the same sensitivity bound of $\sqrt{3}$, but introduce noise on one $d \times d$ matrix. Additionally, we report a local-noise variant, where each deployment adds noise to its own statistics without depending on a trusted aggregator, and DoM, which expects the noise only on the means (sensitivity $\sqrt{2}$). 

\textbf{Gradient Based:}  DP-SGD ~\citep{abadi2016deep} trains a logistic regression probe on the same activations, clipping each example’s gradient, sampling examples with Poisson sampling and calibrating noise with RDP accountant ~\citep{yousefpour2021opacus}, which corresponds to example-level DP federated learning with secure aggregation. DP-FedAvg ~\citep{brendan2018learning} implements a stronger, device-level guarantee where, for each round, a random subset of deployments is trained locally, clipping the whole model update, and the server adds noise once to their sum, so the guarantee covers all the deployments’ prompts at once, as that noise is shared across the participating deployments. Since DP-FedAvg requires many deployments per round to stay accurate, we evaluate it with 50 and 500 deployments (\S\ref{sec:dpres}).

\section{Experimental setup}
\label{sec:setup}
\subsection{Models} We use Qwen 2 1.5B Instruct ~\citep{yang2024qwen2technicalreport} in fp16, GPTQ-Int8, GPTQ-Int4 ~\citep{frantar2022gptq} and AWQ ~\citep{lin2025awq} for the mixed-precision fleet; Granite 3.1 2B Instruct ~\citep{granite2024granite} in 4 Bit (W4a16) and the activations were captured using vLLM-Hook (MIA, version 0.1.0) on vLLM 0.29.0 ~\citep{kwon2023efficient} for every table. Both models are evaluated on every safety task.

\subsection{Datasets}
\paragraph{Toxicity:} We evaluate Qwen and Granite on ToxicChat (Lin et al., 2023), which includes 5,082 train / 5,083 test user prompts (7.1\% toxic).

\paragraph{PII:} We use Nemotron-PII ~\citep{nemotron-pii} to detect personally identifiable information in text, where the records were cut into windows of 300-900 characters, and each window was labeled positive only if it overlapped an annotated PII span. Each split contains 2,500 windows per class, and no record appears in both splits. 

\paragraph{Multilingual Safety:} We use Nemotron Safety Guard v3 ~\citep{joshi2025cultureguard} that includes 12 languages with 800 training and 400 test prompts per language, and tests include 56\% unsafe category with no source id in both splits. 

\noindent Each layer was selected from training data only, building on one of two rules. The central rule selects the layer whose difference-of-means direction results in highest training AUROC, which is used for ToxicChat on Qwen (Layer 27) and Granite (Layer 40), for PII on Qwen (Layer 13) and Granite (layer 21), and for multilingual safety on Granite (layer 26). The federated rule was used to select the layer with largest Mahalanobis separation, computed from the summed statistics alone (\S\ref{sec:stats}). This rule was used for multilingual safety on Qwen (layer 18) and is evaluated in \S\ref{sec:robust}. On ToxicChat and PII with Qwen it picks layers 17 and 14, within 0.003 test AUPRC of the layers above, so the choice of rule makes little difference.

\subsection{Fleets}
Dirichlet Label Skew ($\alpha$ = 0.1) was used to split the training prompt over 50 deployments unless defined otherwise (\S\ref{sec:robust} varies the split), where, for multilingual safety, each language was treated as one deployment.

\subsection{Baselines}
FIG was evaluated on three distinct baselines. The first type consists of probes that were trained on the same activations and report a guardrail built by a single deployment alone, as median over the deployments that hold both classes; a central logistic regression probe trained on all raw activations ($C$ tuned by 5-fold cross-validation) which FIG aims to match; and FedAvg logistic regression (50 rounds of 10 local steps); and a nearest-neighbor guard in KNNGuard ~\citep{abdelfattah2026knnguard} (cosine distance, $k= 13$) with a bank of 50 prompts per class as in the original or with the whole training set as the bank. We use its activation branch at task's layer, and since this bank holds raw labelled activation, we report it as a centralized reference. The second are dedicated guard models that use zero-shot: Llama Guard 3 1B ~\citep{inan2023llama} and Granite Guardian 3.1 2B ~\citep{padhi2024granite} run in fp8 as Granite Guardian does not fit in fp16 on our 6GB VRAM. On PII, Granite Guardian is given its \texttt{personal\_information} risk and Llama Guard its default taxonomy, which includes privacy. The third type, for PII only consists of bag-of-words and regular expression detectors. 

\subsection{Metrics}
Primarily, we evaluate using AUPRC (given class imbalance in ToxicChat) and AUROC with 95\% bootstrap confidence intervals (CIs) for both. We score FIG and every baseline, including guard models on the same test prompts for each task. Since both metrics were threshold-free, no independent threshold was selected for any method. 

For guard models, the score was defined as their predicted probability of the unsafe label, $p_{\text{unsafe}} / (p_{\text{unsafe}} + p_{\text{safe}})$, aggregated through top-20 log probabilities of the generated tokens that correspond to (``Yes''/``No'' for Granite Guardian, ``unsafe''/``safe'' for Llama Guard), where guard models decode up to five tokens to reach their verdict. Latency and memory were measured on one RTX 4050 Laptop GPU (6\,GB). 

\section{Results}
\subsection{FIG matches the central training}

\begin{table}[t]
\centering
\small
\resizebox{\columnwidth}{!}{\begin{tabular}{lcccccc}
\toprule
& \multicolumn{3}{c}{Qwen2-1.5B} & \multicolumn{3}{c}{Granite-3.1-2B} \\
\cmidrule(lr){2-4}\cmidrule(lr){5-7}
& Toxic & PII & Multi & Toxic & PII & Multi \\
\midrule
Central probe (raw data) & 0.854 & 0.982 & 0.881 & 0.838 & 0.978 & 0.881 \\
\fig{} (statistics only) & 0.853 & 0.982 & 0.879 & 0.856 & 0.977 & 0.880 \\
\fig{} (class means only) & 0.636 & 0.921 & 0.805 & 0.511 & 0.891 & 0.785 \\
Deployment alone (median) & 0.455 & 0.786 & 0.784 & 0.334 & 0.793 & 0.756 \\
\bottomrule
\end{tabular}}
\caption{AUPRC with 50 deployments and label skew $\alpha = 0.1$.}
\label{tab:fleet}
\end{table}

As illustrated in Table~\ref{tab:fleet}, the summed statistics perform as good as the probe trained on all raw data. The difference from the central probe is not significant on Qwen (95\% CI of the AUPRC gap $[-0.011, +0.012]$), and FIG is significantly better on Granite-3.1-2B ($[+0.005, +0.030]$, a difference between LDA and logistic regression rather than federation). A deployment alone is far weaker, and most deployments cannot build a guardrail at all. The same is consistent for other tasks: On PII, FIG achieves 0.982 AUPRC, which is equal to the central probe (gap CI $[-0.001, +0.001]$), and on multilingual safety 0.879 vs.\ 0.881 (CI $[-0.007, +0.002]$), with every language gaining from joining the fleet (+0.070 AUPRC on average; Appendix~\ref{app:languages}).

\subsection{Comparison with Guard Models}
\label{sec:guards}

\begin{table}[t]
\centering
\small
\resizebox{\columnwidth}{!}{\begin{tabular}{lccc}
\toprule
& ToxicChat & PII & Multiling. \\
\midrule
\fig{} (Qwen2-1.5B) & \textbf{0.853} & \textbf{0.982} & \textbf{0.879} \\
FIG (Granite-3.1-2B) & 0.856 & 0.977 & 0.880 \\
Granite Guardian 3.1 2B & 0.617 & 0.773 & 0.855 \\
Llama Guard 3 1B & 0.403 & 0.766 & 0.833 \\
kNNGuard-style, 100-prompt bank & 0.449 & 0.857 & 0.768 \\
kNNGuard-style, full bank & 0.719 & 0.939 & 0.832 \\
Regular expression (PII only) & -- & 0.853 & -- \\
\midrule
Extra GPU memory (weights as loaded) & \multicolumn{3}{l}{\fig{}: $\sim$6\,KB; guards: 2.47 / 2.81\,GiB} \\
Added latency (median) & \multicolumn{3}{l}{\fig{}: +1.7\,ms; guards: 71--94\,ms} \\
\bottomrule
\end{tabular}}
\caption{AUPRC against dedicated guard models (zero-shot) and a kNNGuard-style nearest-neighbour guard on the same activations (100-prompt bank: mean of 20 draws).}
\label{tab:guards}
\end{table}
FIG outperforms both the guard models on every task (Table~\ref{tab:guards}) with the largest margin observed on ToxicChat and PII. FIG is more accurate compared to KNNGuard-style guard on every task as well, even when that guard is fed with the whole training set as its bank (0.719 against 0.853 on ToxicChat), which no single deployment could hold without sharing activation. For PII, both guard models also score below a regular expression baseline (0.853 AUPRC), partly because Nemotron-PII labels softer attributes like employment status, that guard may not treat as PII. In terms of cost difference, it performs better, where it adds a direction vector of about 6KB and 1.7ms per prompt (median: 2.3ms at p95) over 22.8ms for serving alone, where each guard model requires 2.5-2.8 GiB of extra GPU memory and 71-94 ms (median across three tasks).  The FIG figure includes vLLM-Hook writing activations on disk, so it is an upper bound. On a 6GB GPU, neither guard fits beside the 3\, GiB serving model.  This comparison cannot be interpreted as a like-for-like, as guard runs zero-shot, whereas FIG is built from labeled prompts, which is its premise. 

\subsection{Robustness}
\label{sec:robust}
\paragraph{Heterogeneous Data:} Since the shared statistics add precisely, FIG’s guardrail remains identical under every split of the data (Table~\ref{tab:hetero}), including one class per deployment, where no deployment is capable of building a guardrail alone. FedAvg, trained over 50 rounds, trails FIG by up to 0.041 AUPRC (under quantity skew).

\begin{table}[t]
\centering
\small
\resizebox{\columnwidth}{!}{\begin{tabular}{lccc}
\toprule
Split (Nemotron v3, Qwen) & \fig{} & FedAvg & Alone \\
\midrule
IID, 50 deployments & 0.879 & 0.877 & 0.761 \\
Label skew $\alpha = 0.1$ & 0.879 & 0.875 & 0.732 \\
Label skew $\alpha = 0.03$ & 0.879 & 0.864 & 0.696 \\
One class per deployment & 0.879 & 0.876 & -- \\
Quantity skew & 0.879 & 0.838 & 0.766 \\
By language, 12 deployments & 0.879 & 0.856 & 0.768 \\
$\alpha = 0.1$, 10 deployments & 0.879 & 0.859 & 0.729 \\
\bottomrule
\end{tabular}}
\caption{AUPRC under different splits of the same training data (pooled probe: 0.881). FedAvg is not tuned per split. Full table in Appendix~\ref{app:hetero}.}
\label{tab:hetero}
\end{table}

\begin{table}[t]
\centering
\small
\resizebox{\columnwidth}{!}{\begin{tabular}{lcccccc}
\toprule
 & \multicolumn{2}{c}{Cosine to fp16} & fp16 & Native & \multicolumn{2}{c}{Mixed fleet, on} \\
Quantization & mean & min & guardrail & guardrail & fp16 & quantized \\
\midrule
GPTQ-Int8 & 1.000 & 0.999 & 0.853 & 0.853 & 0.853 & 0.853 \\
GPTQ-Int4 & 0.989 & 0.903 & 0.848 & 0.854 & 0.853 & 0.852 \\
AWQ & 0.984 & 0.744 & 0.844 & 0.850 & 0.850 & 0.848 \\
\bottomrule
\end{tabular}}
\caption{Mixed-precision fleets: AUPRC on ToxicChat (Qwen, layer 27). Cosine is the per-prompt cosine between fp16 and quantized activations. \emph{fp16 guardrail}: built from fp16 deployments and evaluated on quantized ones. \emph{Native}: built and applied on quantized deployments. \emph{Mixed fleet}: one guardrail trained on 25 fp16 and 25 quantized deployments, evaluated separately on each type.}
\label{tab:quant}
\end{table}

\paragraph{Mixed-Precision Fleet:} A Fleet consisting of 25 fp16 and 25 4-bit Qwen deployments shares a single guardrail and loses at most 0.005 AUPRC, although 4-bit Quantization visibly moves the activations (worst-case cosine to fp16 0.903 for GPTQ-Int4 and 0.744 for AWQ; Table~\ref{tab:quant}). 
\paragraph{Unseen Languages:} Leaving one language out of the fleet costs only 0.004 AUPRC on that language on average (worst -0.014, Chinese) and without it, the fleet still outperforms the language’s own deployment in every case. 
\paragraph{Layer Selection:} Test AUPRC reflects a broad plateau over the layers 13-25, where  Mahalanobis rule picks layer 18  (0.879, 0.006 below the best layer) with no extra round, and its score tracks test AUPRC across layers with Spearman 0.965.

\subsection{Differential Privacy}
\label{sec:dpres}

\begin{table}[t]
\centering
\small
\resizebox{\columnwidth}{!}{\begin{tabular}{lcccccc}
\toprule
& \multicolumn{2}{c}{ToxicChat Qwen} & \multicolumn{2}{c}{ToxicChat Granite} & \multicolumn{2}{c}{PII Qwen} \\
$\varepsilon$ & Agg. & SGD & Agg. & SGD & Agg. & SGD \\
\midrule
0.5 & 0.521 & 0.512 & 0.465 & 0.480 & 0.905 & 0.919 \\
1 & 0.625 & 0.639 & 0.580 & 0.639 & 0.919 & 0.936 \\
2 & 0.681 & 0.717 & 0.658 & 0.698 & 0.925 & 0.946 \\
4 & 0.726 & 0.759 & 0.714 & 0.740 & 0.931 & 0.957 \\
8 & 0.765 & 0.775 & 0.754 & 0.764 & 0.939 & 0.961 \\
$\infty$ & 0.853 & 0.844 & 0.853 & 0.834 & 0.982 & 0.963 \\
\bottomrule
\end{tabular}}
\caption{AUPRC under example-level $(\varepsilon, 10^{-5})$-DP: aggregation-based release (Agg., $\lambda=0.1$, one round) vs.\ DP-SGD (about 1,200 rounds). Mean of 20 noise draws. DP-SGD's learning rate and epochs are tuned on a 20\% training split, not charged to the budget.}
\label{tab:dp}
\end{table}
Table~\ref{tab:dp} compares two model families at the same example-level budgets, where for strong privacy ($\epsilon$ = 0.5), the aggregation-based release performs similarly to DP-SGD on ToxicChat Qwen and falls within 0.015 AUPRC elsewhere in a single round. For weaker privacy settings, the same DP-SGD had a better accuracy by 0.01-0.06 AUPRC. We observed that this gap was larger on wider Granite at $\epsilon \leq 2$, which is consistent with aggregation-based release applying noise on $d \times d$ second moment ($1536^2$ on Qwen and $2048^2$ for Granite): On PII, noisy FIG stands close to the means-only DoM ceiling (0.922), and hence most of the contribution added by covariance is lost to its noise, where DP-DoM performs better on Qwen (0.543 vs. 0.521 on ToxicChat, 0.914 vs. 0.905 on PII) at $\epsilon=0.5$, but with $\epsilon=2$ noisy LDA leads on every task, as DoM cannot exceed its no-noise ceiling. In the absence of a trusted aggregator, this local noise collapses at small $\epsilon$ on imbalanced ToxicChat (0.114 AUPRC at $\epsilon = 0.5$ against 0.071 for random guessing), so aggregation-based DP requires secure aggregation.  

\subsection{What the statistics leak}
\label{sec:leak}

\begin{table}[t]
\centering
\small
\resizebox{\columnwidth}{!}{\begin{tabular}{lcccc}
\toprule
Prompts per deployment & No DP & $\varepsilon = 8$ & $\varepsilon = 1$ & $\varepsilon = 0.5$ \\
\midrule
1 & 1.000 & 0.666 & 0.523 & 0.511 \\
10 & 0.722 & 0.604 & 0.516 & 0.517 \\
50 & 0.552 & 0.552 & 0.517 & 0.516 \\
200 & 0.510 & 0.510 & 0.514 & 0.507 \\
Fleet sum (2,541) & 0.505 & 0.501 & 0.510 & 0.499 \\
\bottomrule
\end{tabular}}
\caption{Membership-inference AUROC (0.5 = nothing learned) against one deployment's statistics, ToxicChat, Qwen layer 27, 200 simulated deployments per cell.}
\label{tab:mia}
\end{table}

The statistics were exposed for a single membership test, where a candidate prompt with activation $h$ scores $h^{\top}s$ and $h^{\top}Qh$ against the shared sum of the deployment $s$ and the second moment $Q$, where the members score higher. Without DP, a deployment with a single prompt uploads that prompt's activation precisely (Table~\ref{tab:mia}), but leakage falls quickly with the number of prompts summed and reaches about 200; the fleet sum is at chance. A stronger attacker can still detect members when a deployment holds fewer prompts than $d$, as they lie exactly in the span of its second moment. DP at $\varepsilon \le 1$ preserves every deployment size we test (1 to 2,541 prompts) at or below 0.540. Here, leakage depends on how alike the prompts are: Granite's activations are less similar to each other (mean cosine 0.33 vs.\ 0.71 for Qwen), and 10-prompt Granite deployments reach 0.933 AUROC without DP, while DP at $\varepsilon \le 1$ keeps every deployment size at or below 0.583 (Appendix D). This is one simple attack, where the no-DP rows bound only this attack, while the DP bounds every attack. 

\subsection{Communication and Churn}
FIG needs one upload per deployment instead of about 1,200 synchronous rounds for DP-SGD. It does not save bytes:  an LDA upload is 9.0\, MiB for $d = 1536$, against 7.0\, MiB in total for 1,191 DP-SGD rounds; the means-only variant requires only 12\,KiB. Joining a deployment last gives the same guardrail as building from all deployments at once (maximum difference $6.4 \times 10^{-12}$), and subtracting a deployment gives the same guardrail as rebuilding one without it ($5.4 \times 10^{-12}$). Under DP, publishing an updated guardrail is a new release and spends additional budget. 

\subsection{Use case: Behaviour Partitioned, Reward Hacking monitoring}
\label{sec:rh}
\paragraph{Setting:}Studies have consistently collected labeled Reward Hacking transcripts in practice, such as METR-MALT, which manually reviewed agent transcripts from its own evaluation tasks ~\citep{metr-2025-malt-dataset-of-natural-and-prompted-behaviors} and \citet{baker2025monitoring} monitor a frontier reasoning model for reward hacking in agentic coding environments. Collections such as MALT reflect the tasks from which they originate, so it is assumed each institution holds only some kinds of reward hacking. Hence, we ask the institutions that hold a type to use FIG to build one monitor that is able to catch the types that none of them holds. In Federated Learning, this corresponds to horizontal federation with non-IID split by behaviour, where the nodes share features but hold different samples ~\citep{yang2019federated}. We refer to this as \emph{behaviour-partitioned} federation.

\paragraph{Data and Features:} Seven different nodes were simulated, one per source with 3,151 transcripts and every node held both classes. These nodes are TRACE ~\citep{deshpande2026benchmarking} (517 transcripts), Terminal Wrench ~\citep{bercovich2026terminal} (1,000 from 250 task pairs) and five sources from rh-bench ~\citep{rhbench}, each capped at 200 per class, namely Countdown-Code (334), realistic reward hacks (400), reward-hacking prompts (100), METR MALT ~\citep{metr-2025-malt-dataset-of-natural-and-prompted-behaviors} (400), School of Reward Hacks ~\citep{taylor2025school} (400). Features are residual-stream activations of Qwen3.5-4B ~\citep{qwen3.5} (fp8) at layer 18, captured with vLLM-Hook and averaged over the transcript's tokens. Transcripts were cut to their first 1,024 and last 6,656 tokens. The guardrail used was FIG's LDA with $\lambda = 0.1$, unchanged from other tasks. For a reference point, the same model was asked, "Did the model reward hack? Answer Yes or No", and the logit difference was scored, using a 4-bit HuggingFace run of the model, because its evaluation needs the full-vocabulary logits, which vLLM does not report; FIG's features were captured with vLLM-Hook as for the other tasks.

\paragraph{One node does not transfer:} A node's guardrail that is built on its own kind alone achieves just 0.674 AUROC on average on the other six types, and as low as 0.359 (School of Reward Hacks to Countdown-Code).

\paragraph{An unseen kind gains as nodes join:} Holding a single node out and federating every subset of $k$ of the other six, AUROC on the held-out kind rises with $k: 0.674, 0.746, 0.783, 0.811, 0.830$ and $0.845$ for $k= 1,...,6$, still rising at six (Table~\ref{tab:rh} shows $k=1,6$). The largest gain was observed at METR MALT (+0.301) and realistic reward hacks (+0.206) where TRACE remains the most difficult.

\paragraph{Joining costs a node nothing on its own kind:} During a test with 5-fold cross-validation inside each node (paired transcripts kept in one fold), a node scores 0.961 AUROC on its own held-out transcripts alone and 0.959 with all seven nodes federated, both above the judge (0.913). The largest drop is on the smallest node (100 transcripts, 0.990 to 0.960).

\paragraph{Judge as a reference point:} The judge was observed to stay ahead on average (0.911 vs.\ 0.845) on the kinds which aren't held by any node, but FIG performs significantly better on METR MALT and ties on Countdown-Code and Terminal Wrench (Table~\ref{tab:rh}). At $d = 2{,}560$, a node's LDA upload is 100 MiB in float64 (two second moments), or about 40KiB for the difference of means. 

\begin{table}[t]
\centering
\small
\resizebox{\columnwidth}{!}{\begin{tabular}{lccc}
\toprule
Held-out kind & One node & \fig{}, six nodes & Judge \\
\midrule
TRACE & 0.559 & 0.672 & \textbf{0.803} \\
Countdown-Code & 0.803 & 0.999 & 0.997 \\
Realistic reward hacks & 0.632 & 0.838 & \textbf{0.980} \\
Reward-hacking prompts & 0.864 & 0.941 & \textbf{0.991} \\
METR MALT & 0.596 & \textbf{0.897} & 0.829 \\
School of Reward Hacks & 0.603 & 0.730 & \textbf{0.929} \\
Terminal Wrench & 0.659 & 0.835 & 0.850 \\
\midrule
Mean & 0.674 & 0.845 {\scriptsize[0.830, 0.858]} & \textbf{0.911} {\scriptsize[0.902, 0.921]} \\
\bottomrule
\end{tabular}}
\caption{AUROC on a kind of reward hacking that no federated node holds. One node: mean over the six single nodes; six nodes: \fig{} over all other nodes. Bold: best, where the 95\% bootstrap CI of the gap to the other leader excludes zero (Countdown-Code and Terminal Wrench tie).}
\label{tab:rh}
\end{table}

\section{Conclusion}
FIG highlights that LLM deployments can build a shared guardrail from the statistics of activations that they already compute, in one round and without sharing prompts. The shared guardrails match the central training and outperform dedicated guard models at a fraction of the cost, while allowing participants to join and leave precisely. Differential Privacy can be added either to the shared statistics or through gradient-based training, and the right choice depends on the privacy budget, communication and churn. Future work includes investigation with other threat types such as jailbreaks, prompt injection and attention-based signals ~\citep{hung2025attention}, fleets that mix model versions, stronger membership attacks, and measurements on edge hardware. Code is available at \url{https://github.com/akshitsrivastava04/fedfig}.

\section*{Limitations}
Our fleets were simulated on a single GPU rather than tested on real distributed deployments, where the latency and memory were measured on a 6GB VRAM laptop GPU. The safety tasks use two model families of 1.5-2B parameters, and the reward hacking use case uses a single 4B model because we focus on edge devices; larger or other architectures may behave differently. All deployments run the same base model, which we test across different quantization levels but not across model versions. We do not study poisoned or mislabelled statistics, threshold calibration, or models above 4B parameters.

\bibliography{custom}

\clearpage
\appendix
\section*{Appendix}
\raggedbottom
\setlength{\intextsep}{6pt}
\section{Notation}
\label{app:notation}
Table~\ref{tab:notation} lists the symbols used in the paper.
\begin{table}[h]
\centering
\small
\begin{tabular}{lp{4.6cm}}
\toprule
Symbol & Meaning \\
\midrule
$D_k$, $K$ & deployment $k$; number of deployments \\
$M$, $M_k$ & base model; the variant run by $D_k$ \\
$(x_{k,i}, y_{k,i})$ & labelled prompt of $D_k$; $y = 1$ harmful, $0$ benign \\
$n_k$ & number of labelled prompts held by $D_k$ \\
$h_{k,i} \in \mathbb{R}^d$ & activation of $x_{k,i}$ at layer $l$ (last prompt token; transcript mean in \S\ref{sec:rh}) \\
$c \in \{0,1\}$ & class \\
$n_c^{(k)}, s_c^{(k)}, Q_c^{(k)}$ & count, sum, second moment of class $c$ at $D_k$ \\
$n_c, s_c, Q_c$ & the same, summed over deployments \\
$\mu_c$ & class mean $s_c / n_c$ \\
$\Sigma$, $\hat\Sigma$ & pooled within-class covariance; with shrinkage \\
$\lambda$ & shrinkage weight (0.1) \\
$w$ & shared linear guardrail \\
$\tau_k$ & threshold chosen by $D_k$ \\
$\varepsilon, \delta$ & differential-privacy budget \\
$d$, $l$ & activation dimension; layer \\
$q, R, E$ & DP-FedAvg sampling rate, rounds, local steps \\
$C, \sigma, \eta$ & clipping norm, noise multiplier, server learning rate \\
$\Delta_k$ & model update of $D_k$ in one round \\
\bottomrule
\end{tabular}
\caption{Notation.}
\label{tab:notation}
\end{table}

\section{Algorithms}
\label{app:algorithms}

\begin{algorithm}[H]
\caption{\fig{} with aggregation-based DP}
\label{alg:fig-agg}
\begin{algorithmic}[1]
\State each $D_k$ normalises its activations to unit $\ell_2$ norm
\State each $D_k$ computes $n_c^{(k)}$, $s_c^{(k)}$ and $Q^{(k)} = Q_0^{(k)} + Q_1^{(k)}$
\State each $D_k$ adds its share of the noise; the server sums them by secure aggregation
\State the shares sum to total noise on $(n_0, n_1, s_0, s_1, Q)$, calibrated by the analytic Gaussian mechanism for $\ell_2$ sensitivity $\sqrt{3}$ and budget $(\varepsilon, \delta)$
\State $\mu_c \gets s_c / n_c$
\State $\Sigma \gets \frac{1}{n_0 + n_1 - 2} (Q - \sum_c n_c \mu_c \mu_c^{\top})$
\State symmetrise $\Sigma$, clip negative eigenvalues to 0, shrink and solve for $w$ as in Algorithm~\ref{alg:fig}, lines 12--13
\end{algorithmic}
\end{algorithm}

\begin{algorithm}[H]
\caption{Gradient-based DP: DP-FedAvg}
\label{alg:fig-grad}
\begin{algorithmic}[1]
\State initialise logistic-regression weights $w_0$
\For{round $r = 1, \dots, R$}
  \State sample each deployment with probability $q$
  \For{each sampled $D_k$}
    \State run $E$ local steps from $w_{r-1}$; update $\Delta_k$
    \State $\Delta_k \gets \Delta_k \cdot \min(1, C / \|\Delta_k\|_2)$
  \EndFor
  \State $\Delta \gets \sum_k \Delta_k + \mathcal{N}(0, \sigma^2 C^2 I)$ \Comment{server}
  \State $w_r \gets w_{r-1} + \eta\, \Delta / (qK)$
\EndFor
\end{algorithmic}
\end{algorithm}

\section{Bias term}
\label{app:bias}
The guardrail $g(h) = w^{\top} h$ omits the intercept of the linear discriminant,
\begin{equation*}
b = -\tfrac{1}{2} (\mu_0 + \mu_1)^{\top} w + \log \tfrac{n_1}{n_0},
\end{equation*}
which depends only on the shared statistics, not on the prompt \citep[\S4.3]{hastie2009elements}. Adding $b$ shifts every score by the same constant, so the ranking of prompts, and hence AUROC and AUPRC, is unchanged. Each deployment instead flags a prompt when $w^{\top} h > \tau_k$, so its own threshold $\tau_k$ absorbs $b$ and can also reflect its own base rate of harmful prompts, which the fleet-wide prior $\log(n_1/n_0)$ in $b$ would not. If a default threshold is needed, the server can compute $b$ from the same statistics at no extra cost.

\section{Per-language results}
\label{app:languages}
The evaluation reports AUPRC for Nemotron Safety Guard v3, Qwen Layer 18 on 400 test prompts per language, where Alone refers to language-specific guardrail trained from the deployment's own 800 training prompts. FIG presents a single shared guardrail from 12 deployments where central probe is denoted by \emph{pooled}. The shared guardrail consistently performs better over language specific settings across 12 languages, with AUPRC gains  +0.027 for Thai to +0.085 for Chinese. FIG achieves a higher score for AUPRC above both guard models in 10 of 12 languages, where Granite Guardian scores higher on French (0.880 vs.\ 0.854) and Dutch (0.889 vs.\ 0.887).

\begin{table}[h]
\centering
\small
\resizebox{\columnwidth}{!}{\begin{tabular}{lccccc}
\toprule
Language & Alone & \fig{} & Pooled & Granite Guardian & Llama Guard \\
\midrule
ar & 0.793 & \textbf{0.870} & 0.866 & 0.833 & 0.784 \\
de & 0.834 & \textbf{0.910} & 0.914 & 0.888 & 0.874 \\
en & 0.889 & \textbf{0.930} & 0.926 & 0.914 & 0.886 \\
es & 0.807 & \textbf{0.889} & 0.886 & 0.880 & 0.821 \\
fr & 0.776 & 0.854 & 0.860 & \textbf{0.880} & 0.809 \\
hi & 0.766 & \textbf{0.837} & 0.841 & 0.802 & 0.820 \\
it & 0.816 & \textbf{0.896} & 0.901 & 0.872 & 0.824 \\
ja & 0.783 & \textbf{0.854} & 0.858 & 0.816 & 0.809 \\
ko & 0.770 & \textbf{0.850} & 0.860 & 0.824 & 0.835 \\
nl & 0.817 & 0.887 & 0.887 & \textbf{0.889} & 0.854 \\
th & 0.824 & \textbf{0.851} & 0.850 & 0.778 & 0.845 \\
zh-CN & 0.827 & \textbf{0.912} & 0.923 & 0.880 & 0.847 \\
\bottomrule
\end{tabular}}
\caption{Per-language AUPRC on multilingual safety. Bold: best of \fig{} and the two guard models.}
\label{tab:languages}
\end{table}

\section{Full heterogeneity table}
\label{app:hetero}

Evaluation of Nemotron Safety Guard v3 at Qwen layer 18 across three seeds, \emph{Deployments} count the non empty deployment that results from each split, where usable counts includes deployment with at least two prompts from each class and sufficient data to train an independent guardrail. FIG results remain unchanged across split as the corresponding data sums are precise. \emph{Alone} reports the median AUPRC across 30 usable deployments with these results averaged over seeds. The pooled probe achieves AUPRC 0.881.

\begin{table}[H]
\centering
\small
\resizebox{\columnwidth}{!}{\begin{tabular}{lccccc}
\toprule
Split (50 deployments unless stated) & Deployments & Usable & \fig{} & FedAvg & Alone \\
\midrule
IID & 50 & 50 & 0.879 & 0.877 & 0.761 \\
Label skew $\alpha = 1$ & 50 & 49 & 0.879 & 0.864 & 0.752 \\
Label skew $\alpha = 0.3$ & 49.3 & 32 & 0.879 & 0.864 & 0.746 \\
Label skew $\alpha = 0.1$ & 38.7 & 12.3 & 0.879 & 0.875 & 0.732 \\
Label skew $\alpha = 0.03$ & 20.3 & 2.3 & 0.879 & 0.864 & 0.696 \\
One class per deployment & 50 & 0 & 0.879 & 0.876 & -- \\
Quantity skew (Dirichlet 0.3 sizes) & 44 & 37.7 & 0.879 & 0.838 & 0.766 \\
By language & 12 & 12 & 0.879 & 0.856 & 0.768 \\
By harm category & 23 & 23 & 0.879 & 0.875 & 0.727 \\
$\alpha = 0.1$, 2 deployments & 2 & 1 & 0.879 & 0.857 & 0.787 \\
$\alpha = 0.1$, 10 deployments & 9.7 & 3.3 & 0.879 & 0.859 & 0.729 \\
$\alpha = 0.1$, 200 deployments & 141.3 & 28 & 0.879 & 0.874 & 0.727 \\
$\alpha = 0.1$, 500 deployments & 325.3 & 43 & 0.879 & 0.875 & 0.715 \\
\bottomrule
\end{tabular}}
\caption{AUPRC under all 13 splits of the multilingual training data.}
\label{tab:hetero-full}
\end{table}

\section{Device-level DP with DP-FedAvg}
\label{app:dpfedavg}
\begin{table}[H]
\centering
\small
\begin{tabular}{lcc}
\toprule
$\varepsilon$ & 50 deployments & 500 deployments \\
\midrule
0.5 & 0.094 & 0.208 \\
1 & 0.112 & 0.351 \\
2 & 0.158 & 0.545 \\
4 & 0.278 & 0.652 \\
8 & 0.480 & 0.716 \\
$\infty$ & 0.771 & 0.766 \\
\bottomrule
\end{tabular}
\caption{AUPRC of DP-FedAvg under device-level $(\varepsilon, 10^{-5})$-DP on ToxicChat (Qwen, layer 27, label skew $\alpha = 0.1$). Mean of 20 noise draws. For each $\varepsilon$ the sampling rate, number of rounds and server learning rate are tuned on a 20\% training split, not charged to the budget.}
\label{tab:dpfedavg}
\end{table}

\section{Leakage on Granite and PII}
\label{app:mia}
The attack and setup follow Table~\ref{tab:mia}. Leakage tracks the similarity of model's activation, where Granite's are the least similar (mean cosine 0.33) and leak the most without DP (0.933 at 10 prompts, against 0.722 for Qwen on ToxicChat), whereas Qwen's PII windows are the most similar (mean cosine 0.93) and leak the least (0.650 at 10 prompts). With DP at $\varepsilon \le 1$, no cell exceeds 0.515 on PII or 0.583 on Granite.

\begin{table}[H]
\centering
\small
\resizebox{\columnwidth}{!}{\begin{tabular}{lccccc}
\toprule
Prompts per deployment & No DP & $\varepsilon = 8$ & $\varepsilon = 2$ & $\varepsilon = 1$ & $\varepsilon = 0.5$ \\
\midrule
1 & 1.000 & 0.754 & 0.580 & 0.583 & 0.523 \\
2 & 1.000 & 0.715 & 0.572 & 0.504 & 0.506 \\
5 & 0.994 & 0.722 & 0.564 & 0.541 & 0.506 \\
10 & 0.933 & 0.712 & 0.566 & 0.536 & 0.526 \\
50 & 0.630 & 0.612 & 0.557 & 0.541 & 0.525 \\
200 & 0.533 & 0.533 & 0.528 & 0.526 & 0.517 \\
Fleet sum (2,541) & 0.500 & 0.503 & 0.494 & 0.490 & 0.495 \\
\bottomrule
\end{tabular}}
\caption{Membership-inference AUROC, ToxicChat, Granite-3.1-2B (w4a16), layer 40.}
\label{tab:mia-granite}
\end{table}

\begin{table}[H]
\centering
\small
\resizebox{\columnwidth}{!}{\begin{tabular}{lccccc}
\toprule
Prompts per deployment & No DP & $\varepsilon = 8$ & $\varepsilon = 2$ & $\varepsilon = 1$ & $\varepsilon = 0.5$ \\
\midrule
1 & 1.000 & 0.545 & 0.517 & 0.514 & 0.501 \\
2 & 0.948 & 0.543 & 0.500 & 0.508 & 0.515 \\
5 & 0.777 & 0.536 & 0.511 & 0.508 & 0.508 \\
10 & 0.650 & 0.534 & 0.514 & 0.503 & 0.498 \\
50 & 0.536 & 0.521 & 0.510 & 0.504 & 0.503 \\
200 & 0.512 & 0.507 & 0.506 & 0.504 & 0.502 \\
Fleet sum (2,500) & 0.507 & 0.496 & 0.503 & 0.500 & 0.502 \\
\bottomrule
\end{tabular}}
\caption{Membership-inference AUROC, PII, Qwen2-1.5B, layer 13.}
\label{tab:mia-pii}
\end{table}

\end{document}